\documentclass[runningheads]{llncs}
\usepackage[T1]{fontenc}
\usepackage{graphicx}
\usepackage{cite}
\usepackage{amsmath,amssymb,amsfonts}
\usepackage{algorithmic}
\usepackage{textcomp}
\usepackage{xcolor}
\usepackage{float}
\usepackage{afterpage}

\def\BibTeX{{\rm B\kern-.05em{\sc i\kern-.025em b}\kern-.08em
    T\kern-.1667em\lower.7ex\hbox{E}\kern-.125emX}}
\begin{document}
\title{Potato-Glow: Utilizing Glow for Vision-Based Anomaly Detection in an Industrial Context: A Comparative Benchmarking Approach}
\titlerunning{Potato-Glow}
\author{Christian Wittke\inst{1} \and
Artur Liebert\inst{1} \and
Andrej Friesen\inst{2} \and
Holger Flatt\inst{2} \and \\
Oliver Niggemann\inst{1}} 
\authorrunning{Wittke et al.}
\institute{Helmut-Schmidt University, 22043 Hamburg, Germany \\
\email{{christian.wittke, artur.liebert, oliver.niggemann}@hsu-hh.de}\\
\url{https://www.hsu-hh.de/imb/} \and
Fraunhofer IOSB, Industrial Automation Branch (IOSB-INA), 32657 Lemgo, Germany\\
\email{{andrej.friesen, holger.flatt }@iosb-ina.fraunhofer.de}\\
\url{https://www.iosb-ina.fraunhofer.de/}}

\maketitle

\begin{abstract}
In industrial food processing, significant financial losses occur due to the approval of substandard or defective potatoes that do not meet quality standards. The challenge is that potatoes vary widely in color, shape, and size, and the image data involved is often complex and nonlinear, making anomaly detection difficult. To address these issues, we explore the use of Glow-based Invertible Neural Networks (INNs) for anomaly detection. While U-NET Autoencoders (UAEs) are effective at capturing complex structures, Glow-based INNs offer advantages in precisely modeling data distributions. Our approach optimizes Glow-based INNs specifically for potato image analysis, leading to improved performance over traditional methods. The enhanced interpretability of Glow-based INNs also supports their integration into industrial settings.
\end{abstract}

\section{Introduction}

Anomaly detection is critical in industrial environments, where early identification of defects significantly improves product quality, improves process efficiency, and reduces costs \cite{Fraunhofer_senke}\cite{tonini_accurate_2024}. In potato processing, defects such as blemishes, discolorations, or abnormal shapes can adversely affect product quality and marketability. Traditional image-based methods for defect identification often rely on Autoencoders (AEs), which learn compressed representations of normal data to identify deviations as potential anomalies \cite{schneider_autoencoders_2022,liebert_anomaly_2022}. The U-NET Autoencoder (UAE) improves this approach by improving feature extraction, leading to more accurate anomaly detection \cite{liebert_automated_Pais}. However, these methods can struggle to detect anomalies in data that exhibit intricate patterns or subtle variations, limiting their effectiveness \cite{talagala_anomaly_2019}.

This paper investigates the use of Invertible Neural Networks (INNs) as an alternative approach for anomaly detection in industrial settings \cite{schirrmeister_understanding_2020}. INNs can model bidirectional transformations without losing information, which may allow for more precise detection of defects. Although this study does not focus on explainability, the inherent transparency of INNs could make them valuable in industrial applications where understanding the decision-making process is crucial.

Focusing on potato defects, we compare the performance of Glow-based INNs with traditional models, including Autoencoders and U-NET Autoencoders. The research addresses the following questions:

\begin{itemize} 
\item \textit{How do Glow-based INNs perform in anomaly detection compared to traditional Autoencoder models?} 
\item \textit{What is the optimal network configuration for a Glow-based INN, particularly when processing lower-resolution images?} 
\end{itemize}

We hypothesize that INNs, with their ability to capture subtle variations, such as faint discolorations that are often missed by other models, can improve detection accuracy and applicability in various industrial contexts. Using experimenting with different levels of architectural complexity, we aim to identify the optimal balance between detection accuracy and computational efficiency. The insights gained from this study are intended to guide model selection for industrial applications, particularly in contexts involving subtle and complex defect patterns.

The remainder of this paper is structured as follows. Section II reviews related work, Section III introduces the glow-based INN for anomaly detection, Section IV presents the results of the case study, and Sections V and VI offer conclusions and future research directions.

%\\
%-Anomaly detection essential for industrial efficiency.\\
%-Large Image databases should be useful to complex systems as INNs\\
%compare to UAE instead of CNNs. 

\section{State of the Art}

\subsection{Autoencoders}

Autoencoders (AEs) are widely used for anomaly detection \cite{ehret_image_2019} due to their ability to learn compact data representations. An Autoencoder comprises an encoder that compresses the input into a latent space and a decoder that reconstructs the input from this latent space. The difference between the original input and the reconstructed output, known as the reconstruction error, identifies anomalies. If the reconstruction error for a new input is significantly higher than for typical inputs, the input is flagged as an anomaly.
\subsection{U-NET Autoencoders}
Liebert et al. modified the U-Net architecture to develop an Autoencoder (UAE) customized to detect defects in concrete structures \cite{liebert_automated_Pais}. This adaptation removes side connections and optimizes the output channels to balance dimension reduction and information retention. The UAE processes B-scan images, distinguishing normal from defective data by comparing reconstruction errors. Pretraining on simulated data followed by fine-tuning with real-world datasets significantly improves defect detection in concrete, showcasing a key advancement in non-destructive testing for civil engineering.

\subsection{Invertible Neural Networks (INNs)}

Invertible Neural Networks (INNs) are a key advancement in deep learning and generative modeling, offering bijective mappings between input and output spaces, enabling exact reversibility and enhanced interpretability. This capability is essential for applications requiring precise control and high accountability, such as image processing, density estimation, and dynamic system modeling.

\subsubsection{Architectural Foundations}

INNs use specialized architectures to ensure that each transformation is reversible, maintaining data integrity throughout processing\cite{kruse2021benchmarking}. The core mechanism is the use of coupling layers, which modify only parts of the input while keeping others unchanged, allowing complex yet reversible transformations. This approach simplifies the computation of the Jacobian determinant, ensuring that the transformations of the network are both tractable and efficient\cite{ishikawa2022universal}.

\subsubsection{The Glow Model}

Glow is a prominent model within Invertible Neural Networks (INNs), particularly known for its effectiveness in density estimation and image processing\cite{kingma_glow_2018}. The model architecture is designed to ensure invertibility and stability while allowing for complex data transformations.

\textit{Flows:} The Glow model is built by stacking a series of flows, where each flow consists of three key components: an ActNorm layer, a coupling layer, and a 1x1 convolution..

    \textit{ActNorm Layer:} The Glow model begins with an ActNorm layer, which performs an affine transformation to normalize the activations of the input data. Specifically, it adjusts the mean and variance of the input to ensure that the data distribution is centered and scaled appropriately. This layer is initialized with data-dependent statistics, making the subsequent training process more stable and efficient by reducing the dependency on the initial parameter values.

    \textit{Coupling Layer:} In the coupling layer, the input is divided into two parts. One part is transformed using a function (typically affine or additive), while the other part remains unchanged. This approach preserves the model's invertibility, as the unchanged portion can be directly recovered, and the transformation applied to the other part can be reversed using the inverse of the function.

    \textit{1x1 Convolution:} The 1x1 convolution is then applied to permute the input channels. Unlike traditional convolutions, this operation is a learned linear transformation across channels, adding flexibility to the model. It enhances the expressiveness of the network by allowing different channels to interact, which is crucial for capturing complex dependencies in the data. Importantly, the 1x1 convolution is invertible, ensuring that the entire flow can be reversed.

These flows are stacked to form the Glow model, allowing it to capture intricate data distributions while maintaining exact reversibility. This architecture makes Glow particularly suitable for tasks requiring precise control and high fidelity, such as image synthesis, super-resolution, and other generative modeling applications.

\subsubsection{Detecting Anomalies with INNs} INNs like the Glow model are increasingly used for anomaly detection due to their ability to model complex data distributions and maintain reversibility. A key advantage is their transparency, which enables visualization of how features lead to anomaly detection, which is crucial in industrial quality assurance. However, challenges such as noise sensitivity and high computational demands limit their real-time or large-scale application.

Although various methods have been proposed to address these issues, they often fall short. This paper explores optimizations to reduce noise sensitivity and computational load, aiming to enhance the performance of Glow-based INNs, potentially surpassing traditional models like Autoencoders (AEs) and U-NET Autoencoders (UAEs) in detecting subtle anomalies in industrial settings.
\section{Solution Approach}
\label{sec:solution}

The problem addressed in this study involves detecting anomalies in potato images, where each image is represented as a 3D tensor of dimensions \(256 \times 256 \times 3\) (corresponding to the pixel dimensions and color channels). The goal is to develop a neural network that approximates a  function  \(f: \mathbb{R}^{256 \times 256 \times 3} \rightarrow \mathbb{R}^{256 \times 256 \times 3}\), which reconstructs an input image as accurately as possible. Since the model is trained only on normal images, it is expected to produce higher reconstruction errors for anomalous images, allowing these errors to be used as indicators of defects.

This study presents and evaluates a Glow-based Invertible Neural Network (INN) specifically designed for anomaly detection in potato images. The solution is structured to address the challenge of identifying and classifying various defect types---such as blemishes, discolorations, and abnormal shapes---by effectively distinguishing them from defect-free potatoes. The Glow-based INN architecture is optimized for this task and benchmarked against traditional approaches like Autoencoder (AE) and U-NET Autoencoder (UAE) models.

\subsection{Dataset}
The dataset consists of 2,976 potato images categorized into the following groups:
\begin{itemize}
    \item 2,022 images of defect-free potatoes, serving as the baseline for normal data.
    \item 55 images of potatoes with discolorations.
    \item 185 images of potatoes with abnormal shapes.
    \item 714 images of potatoes with surface blemishes.
\end{itemize}

\begin{figure}[h!]
    \centering
    \begin{minipage}{0.45\textwidth}
        \centering
        \includegraphics[width=\textwidth,height=0.25\textheight,keepaspectratio]{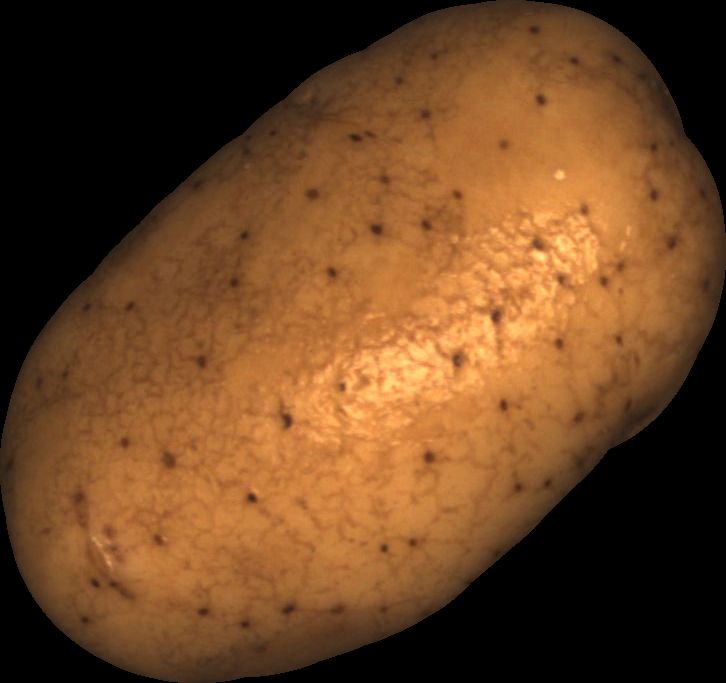}
        \text{(A) normal}
    \end{minipage}
    \hfill
    \begin{minipage}{0.45\textwidth}
        \centering
        \includegraphics[width=\textwidth,height=0.27\textheight,keepaspectratio]{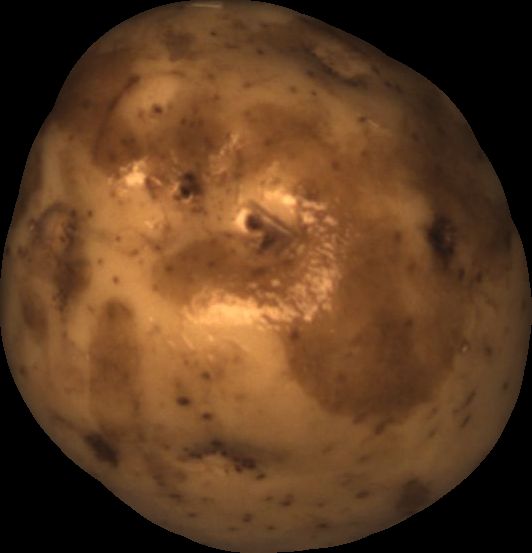}
        \text{(B) discolorations}
    \end{minipage}
    \begin{minipage}{0.45\textwidth}
        \centering
        \includegraphics[width=\textwidth,height=0.24\textheight,keepaspectratio]{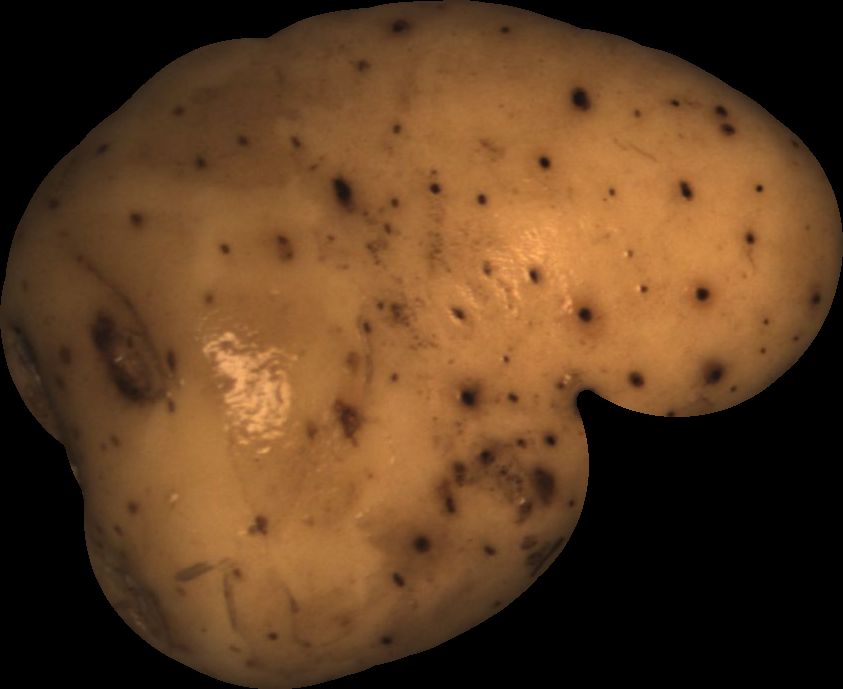}
        \text{(C) abnormal shape}
    \end{minipage}
    \hfill
    \begin{minipage}{0.45\textwidth}
        \centering
        \includegraphics[width=\textwidth,height=0.25\textheight,keepaspectratio]{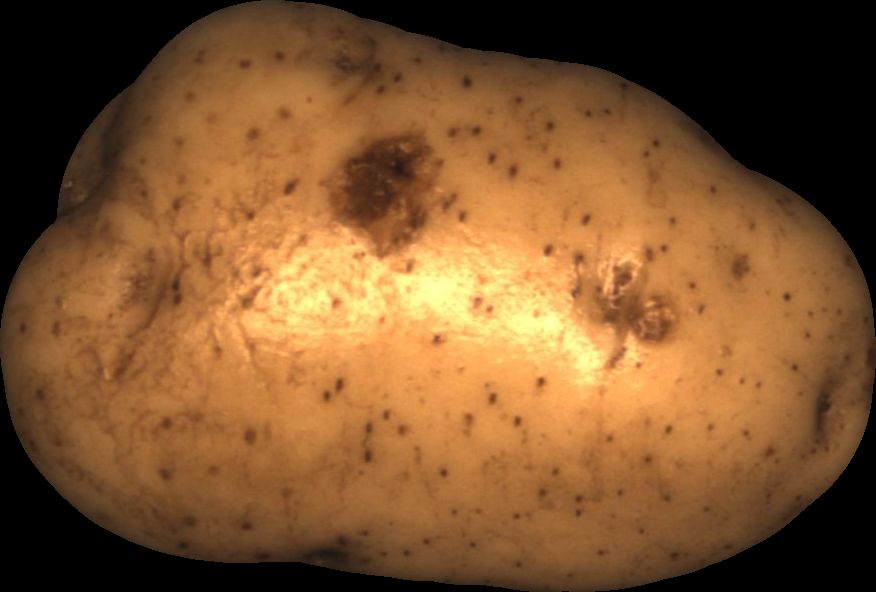}
        \text{(D) surface blemishes}
    \end{minipage}
    \caption{Examples of potato samples with and without imperfections.}
    \label{fig:all_images}
\end{figure}

As shown in Figure \ref{fig:all_images}, these images were carefully labeled and verified by experts at the Fraunhofer IOSB-INA and were used in the development of an AI-based robotic system for food quality checks \cite{Fraunhofer_flatt}. The dataset was divided into training, validation, and test sets to ensure robust anomaly detection. Specifically, 10\% of the defect-free images were reserved for validation and another 10\% for testing. The models were trained on the remaining dataset, with the validation set used during training to tune model performance. The final evaluation was conducted using the test set, focusing on the model's ability to detect and classify anomalies.

\subsection{Model Architecture}
\begin{figure}[H]
    \centering
    \includegraphics[width=1\linewidth]{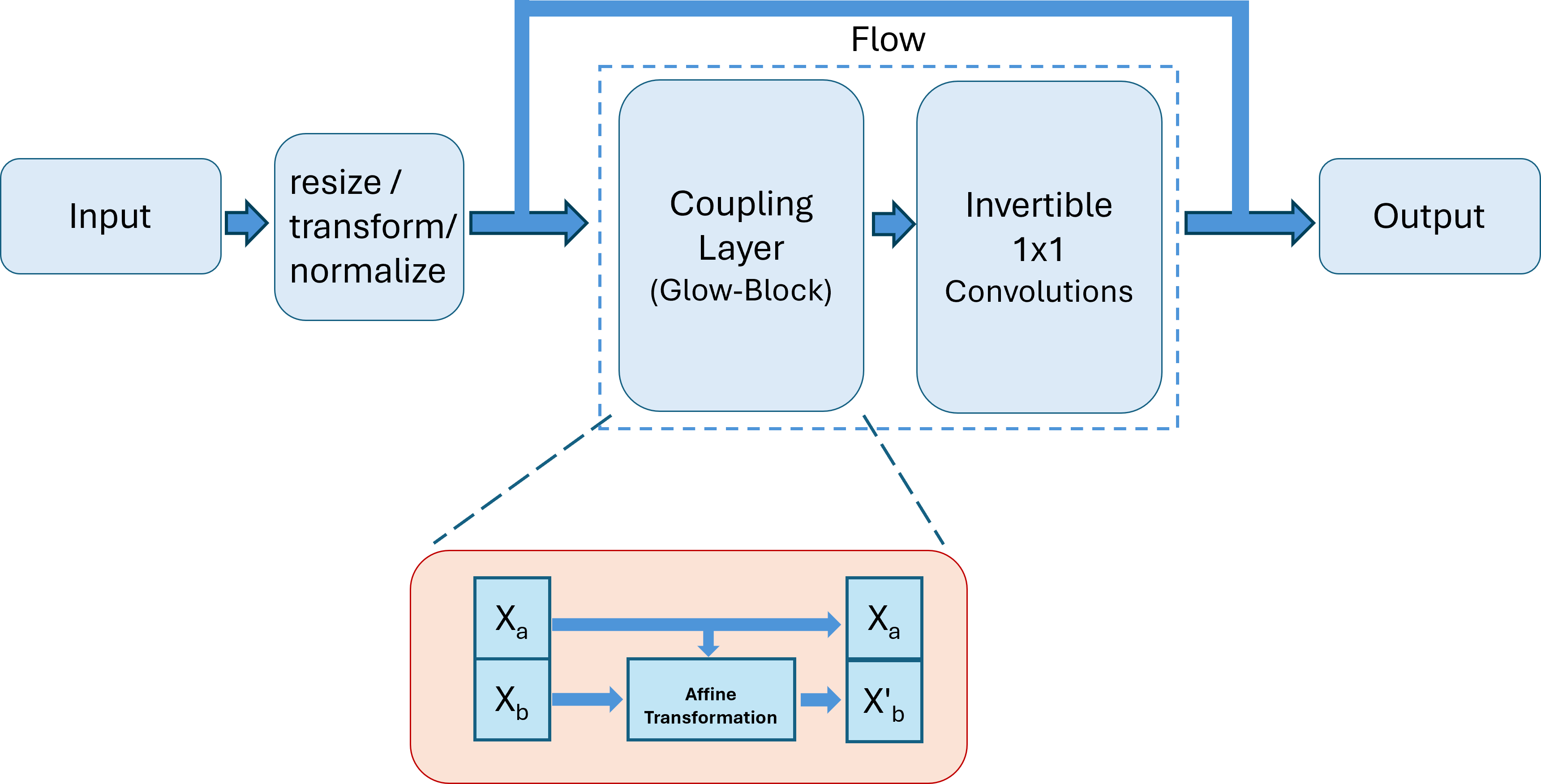}
    \caption{Glow architecture scheme used in this study.}
    \label{fig:Glow_scheme}
\end{figure}

The solution employs a modified Glow architecture specifically designed to process detailed potato image data and effectively distinguish between normal and defective samples. The architecture, depicted in Figure \ref{fig:Glow_scheme}, begins by resizing and normalizing the input images. These preprocessed images are then passed through several sequential flows, each consisting of a Glow block and an invertible 1x1 convolution. These components work together to capture intricate patterns in the data while preserving the ability to reverse transformations, a key feature of Glow networks.

\begin{itemize}
    \item \textbf{Glow Block}: In a Glow block, the input is split into two parts: \(X_a\) and \(X_b\). \(X_a\) remains unchanged, while \(X_b\) undergoes a transformation controlled by an affine transformation, parameterized by convolutional layers that process \(X_a\). These layers use a sequence of 3x3 and 5x5 convolutions to capture both fine and broad features, generating scale and shift parameters that ensure the transformation of \(X_b\) is invertible. This allows the network to learn complex patterns and maintain the ability to reverse the transformations.
    \item \textbf{Invertible 1x1 Convolution}: Following the Coupling Layer, each block includes an Invertible 1x1 Convolution, which applies an orthogonal weight matrix initialized via QR decomposition. This maintains the model's invertibility, crucial for the generative modeling capabilities of the INN.
\end{itemize}

\subsection{Training Strategy}
Given the computational demands of Glows, particularly when processing detailed image data, an efficient batch processing strategy was essential. To manage memory constraints, gradient accumulation was used with smaller batch sizes (4, 8, 16), accumulating gradients over 4 batches before updating weights. This approach ensured training stability and allowed the model to be trained effectively even with limited computational resources.

The INN was trained using the Adam optimizer, which was selected for its ability to adapt learning rates for individual parameters, providing faster convergence and better performance in complex optimization landscapes like those encountered in deep neural networks. Hyperparameters such as learning rate, weight decay, and batch size were carefully tuned to balance the trade-off between model accuracy and training efficiency. The learning rate was adjusted to prevent overshooting minima during optimization, while weight decay was applied to prevent overfitting by penalizing large weights. Batch size was optimized to maintain a balance between training speed and stability.

The Mean Squared Error (MSE) loss function was employed to guide the training process, as it is well-suited for tasks requiring precise image reconstruction, ensuring that the model effectively learns to differentiate between normal and defective potatoes based on reconstruction errors.

Regularization techniques, such as dropout, were applied to enhance model robustness by preventing overfitting and encouraging the learning of more resilient features. Dropout was particularly useful in ensuring that the network generalizes well to unseen data, which is crucial for reliable anomaly detection in real-world applications.

\section{Results}
The evaluation of the Glow-based INN yielded several significant findings, which are discussed in detail below. In this study, we analyzed three distinct types of anomalies: color, shape, and spot anomalies. For each model---Glow-based INN, traditional Autoencoder (AE), and U-NET Autoencoder (UAE)---an adaptive threshold was applied to optimize anomaly detection.

The threshold for each anomaly type was determined by calculating Youden's J statistic, balancing sensitivity and specificity. This approach allowed us to fine-tune the threshold according to the specific characteristics of each anomaly type, enhancing the accuracy of distinguishing between normal and anomalous data.

Additionally, we conducted a comprehensive comparison with traditional AE and UAE models to benchmark the effectiveness of the INN.

\subsection{Network Configuration}
After extensive experimentation, it was found that a compact network with 2 Glow blocks was optimal for processing 32x32 pixel images. While Glow networks typically employ 6 or more flows to capture complex data patterns, our approach showed that even with just 2 flows, the network could effectively perform anomaly detection with high computational efficiency. Optimizing the coupling layers with a hidden dimension of 256 provided a well-balanced trade-off between feature extraction and computational demands. 

This smaller architecture minimized overfitting while successfully capturing the essential features needed for accurate anomaly detection. The decision to use a more compact architecture underscores the importance of aligning network complexity with the specific requirements of the task, ensuring that the network remains efficient and capable of identifying subtle defects in potato images.

\subsection{Decision to Omit ActNorm Layer}
In the initial design, an ActNorm layer was considered for normalizing activations, as is typical in Glow models. However, experiments showed that omitting the ActNorm layer improved performance by making anomalies more pronounced, enhancing defect detection. This omission also reduced computational overhead, which was beneficial given the consistent lighting and minimal exposure variations in the dataset.

\subsection{Performance Comparison with AE and UAE}
To address the first research question, we benchmarked the Glow-based INN against the AE and UAE models. This comparison was conducted using several key metrics: Accuracy, Precision, Recall, F1 Score, and the Area Under the ROC Curve (AUC).

\subsubsection{ROC Curve Analysis}
\begin{figure}[h!]
    \centering
    % Erste (größere) Grafik in der Mitte
    \begin{minipage}[b]{0.45\textwidth}
        \centering
        \includegraphics[width=\textwidth]{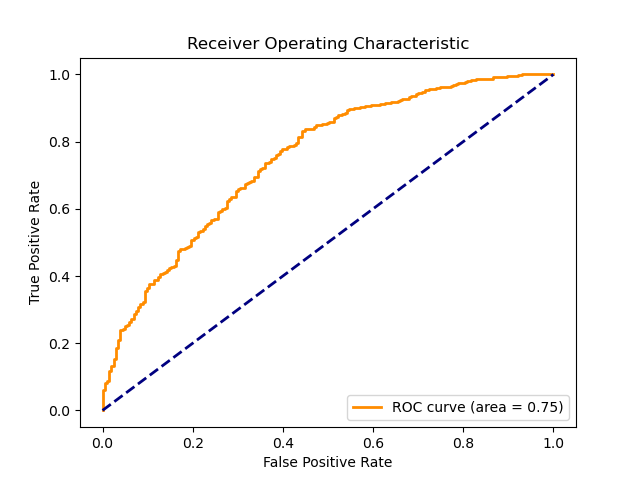}
        \text{(A)}
    \end{minipage}

    % Zwei kleinere ROC-Kurven nebeneinander
    \begin{minipage}[b]{0.45\textwidth}
        \centering
        \includegraphics[width=\textwidth]{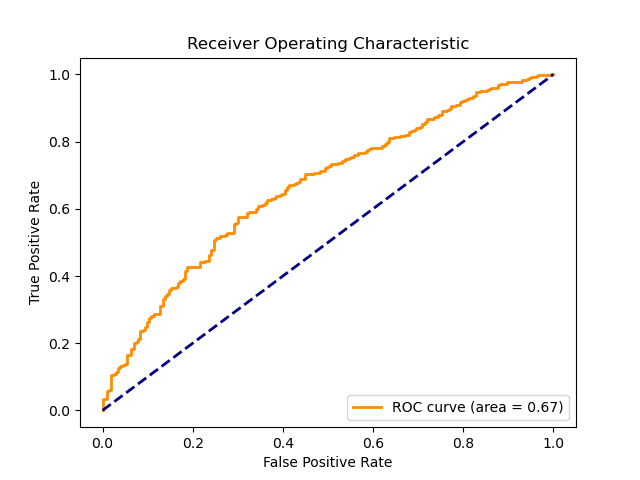}
        \text{(B)}
    \end{minipage}
    \hfill
    \begin{minipage}[b]{0.45\textwidth}
        \centering
        \includegraphics[width=\textwidth]{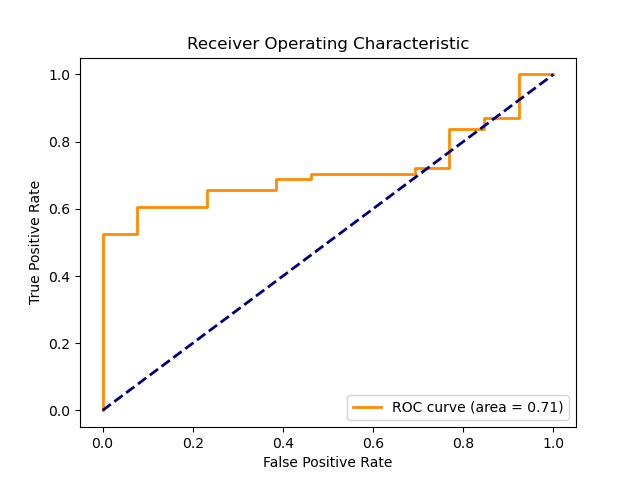}
        \text{(C)}
    \end{minipage}

    \caption{ROC Curves of (A): GLOW, (B): autoencoder and (C): U-NET autoencoder}
    \label{fig:roc_curve}
\end{figure}

The ROC curves for the Glow-based INN, AE, and UAE models are shown in Figure \ref{fig:roc_curve}. The Glow model outperforms both AE and UAE, demonstrating better discrimination between normal and anomalous potatoes.

The UAE's ROC curve may appear more step-like compared to the Glow and AE models. This could be due to differences in how the models handle feature extraction and threshold setting, where the UAE's architecture might lead to fewer distinct threshold values, resulting in a less smooth curve.

\subsubsection{Metric Comparison}
Table \ref{tab:metrics} provides a detailed comparison of the performance metrics across the Glow model with each anomaly type. We evaluated the models using accuracy, precision, recall, F1 score, and area under the ROC curve (AUC).

Accuracy measures the overall correctness of the model's predictions. However, since our dataset is imbalanced, accuracy alone may not fully reflect performance. Precision focuses on the proportion of true positives among all positive predictions, while recall measures how well the model identifies all actual positives. The F1 score combines precision and recall into a single metric to balance these aspects. AUC represents the model's ability to distinguish between normal and anomalous potatoes across different thresholds.

\begin{table}[H]
    \centering
    \begin{tabular}{|l|c|c|c|}
        \hline
        \textbf{Metric} & \textbf{Autoencoder} & \textbf{UNET-Autoencoder} & \textbf{Glow} \\ \hline
        Accuracy        & 68.9\% / 65.9\% / 59.5\%  & 76.4\% / 73\% / 66\%  & 62\% / 71.9\% / 76.6\%  \\ \hline
        Precision       & 0.333 / 0.620 / 0.869    & 0.337 / 0.627 / 0.878    & 0.343 / 0.664 / 0.867    \\ \hline
        Recall          & 0.455 / 0.741 / 0.566    & 0.525 / 0.855 / 0.653    & 0.855 / 0.832 / 0.828    \\ \hline
        F1 Score        & 0.385 / 0.675 / 0.685    & 0.423 / 0.741 / 0.752    & 0.490 / 0.739 / 0.847    \\ \hline
        AUC             & 0.612 / 0.718 / 0.657    & 0.648 / 0.761 / 0.696    & 0.755 / 0.777 / 0.745    \\ \hline
    \end{tabular}
    \caption{Performance metrics for Autoencoder, U-NET Autoencoder, and Glow-based INN models across anomaly types: Color / Shape / Spots.}
    \label{tab:metrics}
\end{table}
The results show that the Glow-based INN generally outperformed the AE and UAE models, particularly in terms of F1 score and AUC, indicating its superior capability in handling various types of anomalies.
\subsubsection{Confusion Matrix Analysis}
\begin{figure}[h!]
    \centering
    \begin{minipage}{0.32\textwidth}
        \centering
        \includegraphics[width=\textwidth]{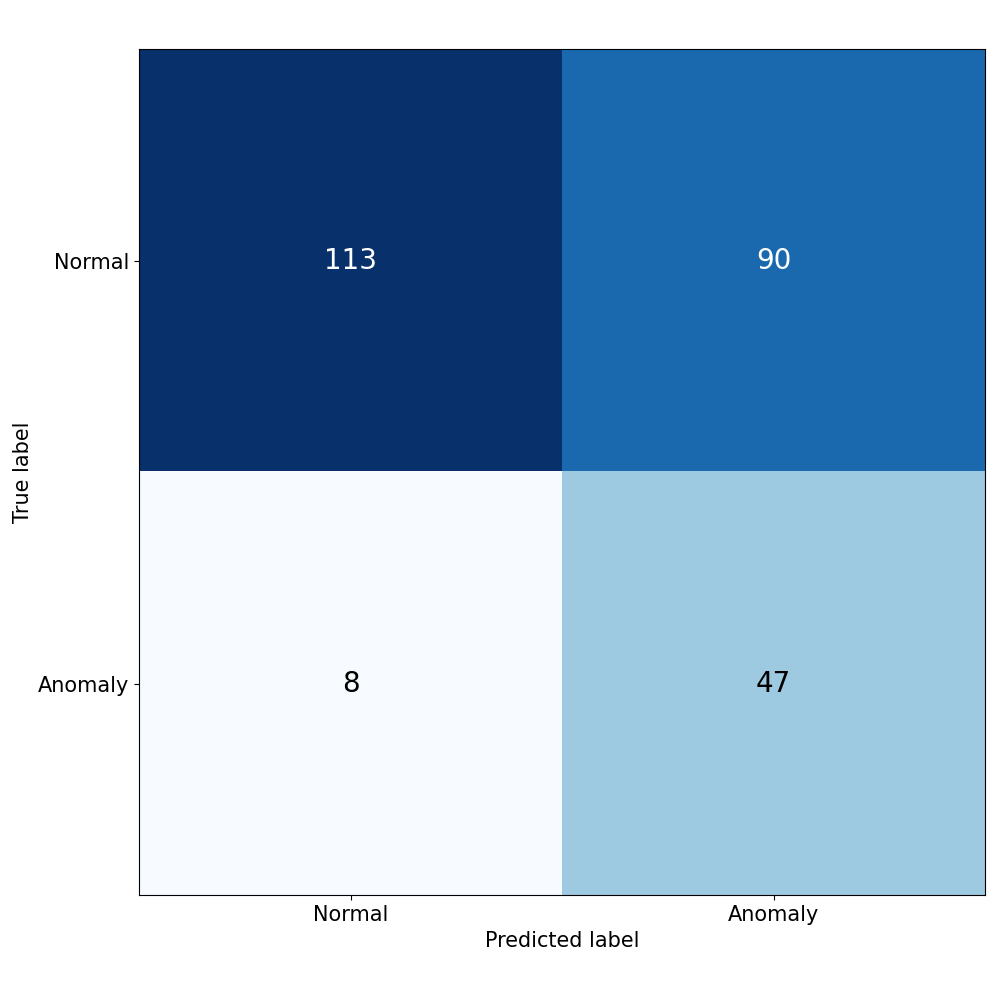}
    \end{minipage}
    \hfill
    \begin{minipage}{0.32\textwidth}
        \centering
        \includegraphics[width=\textwidth]{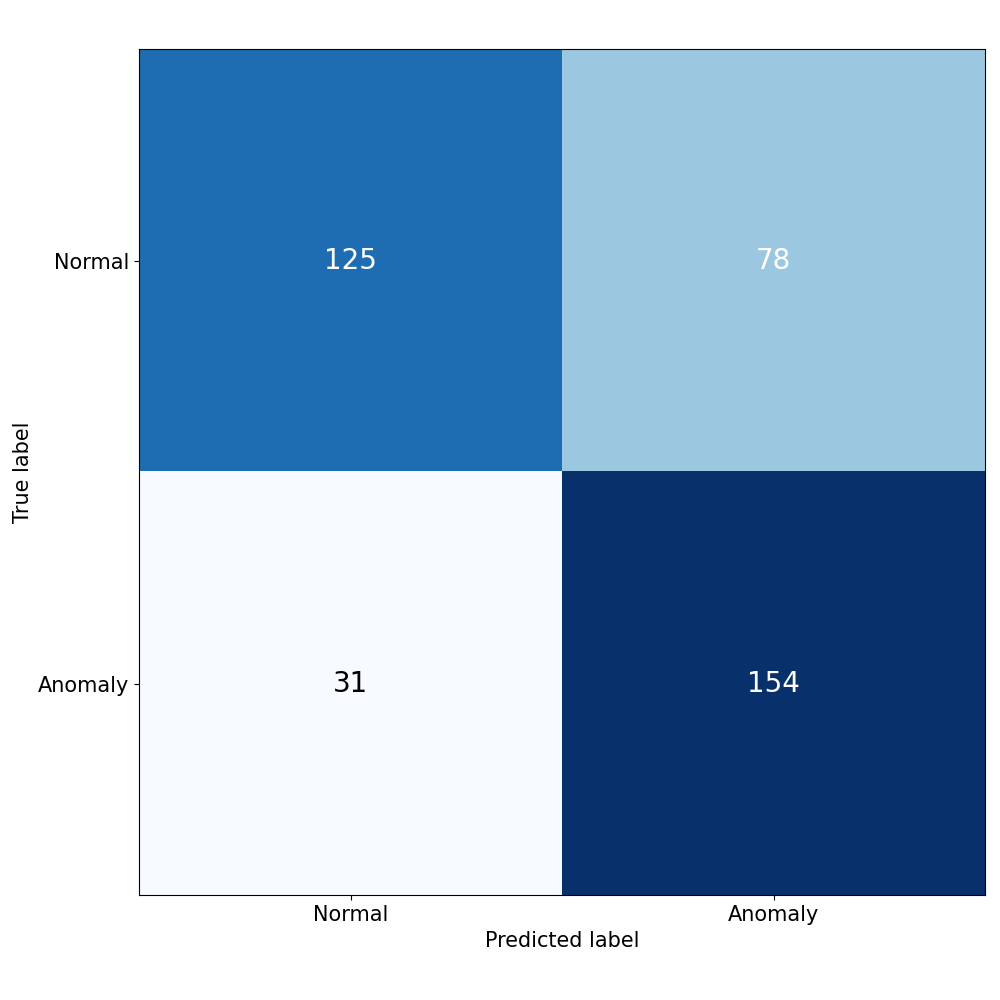}
    \end{minipage}
    \hfill
    \begin{minipage}{0.32\textwidth}
        \centering
        \includegraphics[width=\textwidth]{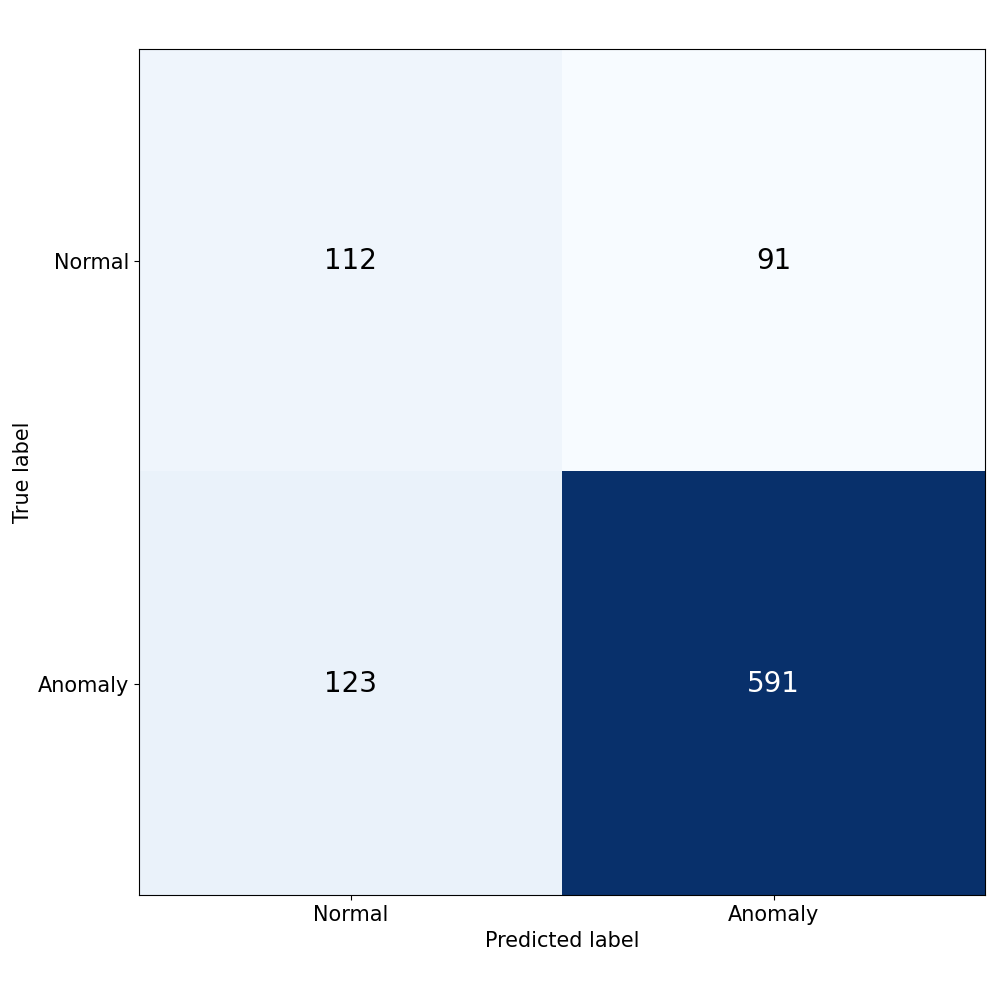}
    \end{minipage}
    \caption{Confusion Matrices for Different Anomaly Types: Color (left), Shape (center), and Spot (right).}
    \label{fig:confusion}
\end{figure}

To assess the performance of the Glow-based INN, we used confusion matrices to analyze three anomaly types: shape, spot, and color. These matrices, as shown in Figure \ref{fig:confusion}, provide a detailed breakdown of the model's performance across each type of anomaly.
For shape anomalies, the model achieved 125 true negatives and 154 true positives but had 78 false positives and 31 false negatives. 
In detecting spot anomalies, it performed well with 591 true positives and 112 true negatives, though it also recorded 91 false positives and 123 false negatives. 
For color anomalies, the model identified 113 true negatives and 47 true positives, with 90 false positives and 8 false negatives.

While the model effectively detects anomalies, the higher rates of false positives in spot anomalies and false negatives in color anomalies suggest areas for further refinement. Nonetheless, the Glow-based INN demonstrates strong potential in handling diverse anomaly types.

\subsection{Hyperparameter Optimization}
Through hyperparameter tuning with Optuna, the Glow-based INN achieved the highest AUC at a resolution of 32x32, as shown in Table \ref{tab:model_parameters}. The AUC is important as it indicates the model's ability to distinguish between normal and anomalous potatoes across various thresholds. The strong performance at this lower resolution likely results from noise reduction during resizing, enhancing the Glow network's effectiveness in anomaly detection.

For comparison, AE and UAE models were also optimized using Optuna. The UAE performed best at 128x128 resolution, while the AE achieved optimal results at 300x300.

\begin{table}[h!]
\centering
\begin{tabular}{|l|c|c|c|}
\hline
\textbf{Parameter} & \textbf{Autoencoder (AE)} & \textbf{U-NET Autoencoder (UAE)} & \textbf{Glow} \\ \hline
\textbf{Batch Size} & 32 & 16 & 6 \\ \hline
\textbf{Epochs} & 100 & 100 & 150 \\ \hline
\textbf{Learning Rate} & 0.0001 & 0.0001 & 0.00037 \\ \hline
\textbf{Weight Decay} & 1e-05 & 1.25e-05 & 1.25e-07 \\ \hline
\textbf{Image Size} & 300x300 & 128x128 & 32x32 \\ \hline
\end{tabular}
\caption{Comparison of model parameters for AE, UAE, and Glow.}
\label{tab:model_parameters}
\end{table}

Interestingly, the Glow-based INN excelled with smaller images (32x32 pixels), while AE and UAE models performed better with larger images. This difference arises because the Glow-based INN captures global patterns and benefits from noise reduction at lower resolutions, while AE and UAE models rely on larger images to extract finer details from latent spaces.

These findings highlight the importance of carefully tuning both architecture and training parameters. The clamp value (1.5) used in the Glow model helps limit activation magnitudes, stabilizing training. Dropout was set at 0.5 for the Glow model, where it showed the best effect on performance, while dropout did not show significant effects in the AE and UAE models in this study.

\section{Conclusion}
This study evaluated the effectiveness of INNs for industrial anomaly detection, comparing them with traditional models like AE and UAE. The results indicate that, within the context of this study and dataset, INNs outperformed AE and UAE models in detecting certain types of anomalies, particularly in terms of precision and F1 Score for various anomaly types. However, the performance varied depending on the specific anomaly being detected.

For detecting anomalies related to spots, the INN demonstrated the highest performance, achieving superior F1 Score and AUC values compared to the AE and UAE. Conversely, for color-based anomalies, the INN achieved high recall but at the expense of precision, leading to a significant number of false positives. The AE performed more consistently across shape anomalies but was less effective in precision and recall compared to the INN.

Despite the strong performance in anomaly detection, all models, including the INN, struggled with a high rate of false positives, incorrectly flagging a substantial number of normal potatoes as defective. This issue of over-detection was particularly pronounced in color anomalies, where the trade-off between high recall and precision remains challenging.

INNs offer promising advantages, particularly in their ability to detect complex anomalies, such as subtle discolorations and irregular shapes that may be difficult for other models to capture. Their architecture, which supports invertible transformations, allows for precise modeling of data distributions and helps in maintaining detailed information throughout the detection process. Additionally, the architecture's ability to efficiently handle noise through these reversible transformations reduces noise sensitivity and computational load, making INNs well-suited for industrial applications where processing efficiency and accuracy are crucial.
These features make INNs particularly suitable for industrial applications where precision and computational efficiency are critical. Their ability to effectively handle complex and subtle defects, combined with their optimized performance, suggests they could be highly beneficial in real-world settings where accurate and efficient anomaly detection is essential.

In conclusion, INNs show substantial potential for industrial anomaly detection, especially in detecting complex anomalies like spots. However, the challenge remains in reducing the false positive rate to minimize unnecessary rejection of good potatoes.

%Vorteile von INNs gegenüber traditionellen Methoden
%praktische implikationen
%Bedeutung?

\section{Future Research}

This study has shown that Glow-based Invertible Neural Networks are a viable and competitive option for industrial anomaly detection, performing well compared to traditional methods like Autoencoders and U-NET Autoencoders.

Future research should further explore the potential of INNs, particularly focusing on their explainability. Understanding how INNs make decisions could enhance their practical application in industrial settings by allowing users to visualize and interpret the anomaly detection process, moving beyond the "black box" approach. This could lead to more robust and trustworthy models.

Additionally, optimizing the use of log-likelihood ratios within INNs, as suggested by Schirrmeister et al. \cite{schirrmeister_understanding_2020}, may improve performance, especially with larger and more complex datasets. Expanding the application of INNs to video analysis, by processing anomalies frame by frame, could provide a more dynamic and comprehensive approach to detecting defects in real-time industrial processes.

By addressing these areas, future research can unlock the full potential of INNs, making them a more robust, transparent, and widely applicable tool for industrial anomaly detection.

%\input{7Acknowledgement.tex}

%\break

\bibliographystyle{splncs04}
\bibliography{references} 

@article{Fraunhofer_flatt,
  title={{Automatisierte Qualitätskontrolle: Kartoffeln, KI und Roboter (in German)}},
  author={Gutknecht-Stöhr, M. and Friesen, A. and Flatt, H. and Habeck, T. and Großehagenbrock, J.},
  journal={atp magazin},
  volume={10},
  pages={72 ff},
  year={2019}
}

@inproceedings{Fraunhofer_senke,
  title={Deep Learning-Based Localisation of Combine Harvester Components in Thermal Images},
  author={Senke, Hanna and Sprute, Dennis and Büker, Ulrich and Flatt, Holger},
  booktitle={Forum Bildverarbeitung 2024},
  year={2024},
  address={Karlsruhe},
  month={Nov.}
}

@inproceedings{liebert_automated_Pais,
	title = {Automated Impact Echo Spectrum Anomaly Detection using U-Net Autoencoder},
	booktitle = {The 13th Conference on Prestigious Applications of Intelligent Systems ({PAIS}-2024)},
	author = {Liebert, Artur and Dethof, Fabian and Keßler, Sylvia and Niggemann, Oliver},
	langid = {english},
}

@inproceedings{liebert_anomaly_2022,
	title = {Anomaly {Detection} with {Autoencoders} as a {Tool} for {Detecting} {Sensor} {Malfunctions}},
	doi = {10.1109/ICPS51978.2022.9816908},
	booktitle = {2022 {IEEE} 5th {International} {Conference} on {Industrial} {Cyber}-{Physical} {Systems} ({ICPS})},
	publisher = {IEEE},
	author = {Liebert, Artur and Weber, Wolfgang and Reif, Sebastian and Zimmering, Bernd and Niggemann, Oliver},
	year = {2022},
}

@misc{kingma_glow_2018,
	title = {Glow: Generative Flow with Invertible 1x1 Convolutions},
	url = {http://arxiv.org/abs/1807.03039},
	shorttitle = {Glow},
	number = {{arXiv}:1807.03039},
	publisher = {{arXiv}},
	author = {Kingma, Diederik P. and Dhariwal, Prafulla},
	eprinttype = {arxiv},
	eprint = {1807.03039 [cs, stat]},
}

@article{ehret_image_2019,
	title = {Image Anomalies: a Review and Synthesis of Detection Methods},
	volume = {61},
	issn = {0924-9907, 1573-7683},
	url = {http://arxiv.org/abs/1808.02564},
	doi = {10.1007/s10851-019-00885-0},
	shorttitle = {Image Anomalies},
	pages = {710--743},
	number = {5},
	journaltitle = {Journal of Mathematical Imaging and Vision},
	shortjournal = {J Math Imaging Vis},
	author = {Ehret, Thibaud and Davy, Axel and Morel, Jean-Michel and Delbracio, Mauricio},
	urldate = {2024-08-15},
	date = {2019-06},
	langid = {english},
	eprinttype = {arxiv},
	eprint = {1808.02564 [cs]},
}

@misc{kruse2021benchmarking,
      title={Benchmarking Invertible Architectures on Inverse Problems}, 
      author={Jakob Kruse and Lynton Ardizzone and Carsten Rother and Ullrich Köthe},
      year={2021},
      eprint={2101.10763},
      archivePrefix={arXiv},
      primaryClass={cs.LG}
}

@misc{ishikawa2022universal,
      title={Universal approximation property of invertible neural networks}, 
      author={Isao Ishikawa and Takeshi Teshima and Koichi Tojo and Kenta Oono and Masahiro Ikeda and Masashi Sugiyama},
      year={2022},
      eprint={2204.07415},
      archivePrefix={arXiv},
      primaryClass={cs.LG}
}

@misc{schirrmeister_understanding_2020,
	title = {Understanding Anomaly Detection with Deep Invertible Networks through Hierarchies of Distributions and Features},
	url = {http://arxiv.org/abs/2006.10848},
	number = {{arXiv}:2006.10848},
	publisher = {{arXiv}},
	author = {Schirrmeister, Robin Tibor and Zhou, Yuxuan and Ball, Tonio and Zhang, Dan},
	urldate = {2024-08-14},
	date = {2020-11-02},
	langid = {english},
	eprinttype = {arxiv},
	eprint = {2006.10848 [cs, stat]},

}

@misc{tonini_accurate_2024,
	title = {Accurate and fast anomaly detection in industrial processes and {IoT} environments},
	url = {http://arxiv.org/abs/2404.17925},
	number = {{arXiv}:2404.17925},
	publisher = {{arXiv}},
	author = {Tonini, Simone and Vandin, Andrea and Chiaromonte, Francesca and Licari, Daniele and Barsacchi, Fernando},
	urldate = {2024-08-20},
	date = {2024-04-27},
	langid = {english},
	eprinttype = {arxiv},
	eprint = {2404.17925 [cs, stat]},
	
}

@inproceedings{schneider_autoencoders_2022,
	location = {New Orleans, {LA}, {USA}},
	title = {Autoencoders - A Comparative Analysis in the Realm of Anomaly Detection},
	rights = {https://doi.org/10.15223/policy-029}      ,
	isbn = {978-1-66548-739-9},
	url = {https://ieeexplore.ieee.org/document/9857253/},
	doi = {10.1109/CVPRW56347.2022.00216},
	eventtitle = {2022 {IEEE}/{CVF} Conference on Computer Vision and Pattern Recognition Workshops ({CVPRW})},
	pages = {1985--1991},
	booktitle = {2022 {IEEE}/{CVF} Conference on Computer Vision and Pattern Recognition Workshops ({CVPRW})},
	publisher = {{IEEE}},
	author = {Schneider, Sarah and Antensteiner, Doris and Soukup, Daniel and Scheutz, Matthias},
	urldate = {2024-08-20},
	date = {2022-06},
	langid = {english},
}

@article{talagala_anomaly_2019,
	title = {Anomaly Detection in High Dimensional Data},
	author = {Talagala, Priyanga Dilini and Hyndman, Rob J and Smith-Miles, Kate},
	date = {2019},
	langid = {english},
}

\end{document}